\documentclass[letterpaper]{article} 
\usepackage{aaai2027}  
\usepackage[hyphens]{url}  
\usepackage{graphicx} 
\usepackage{natbib}  
\usepackage{caption} 
\usepackage{algorithm}
\usepackage{algorithmic}
\usepackage{multirow}

\usepackage{newfloat}
\usepackage{listings}
\DeclareCaptionStyle{ruled}{labelfont=normalfont,labelsep=colon,strut=off} 
\floatstyle{ruled}
\newfloat{listing}{tb}{lst}{}
\floatname{listing}{Listing}

\usepackage{booktabs}

\title{SPAN: Salient Point-Guided Supervision for Zero-Shot Video Moment Retrieval}
\author{
    Wenjie Peng\textsuperscript{\rm 1},
    Quhui Ke\textsuperscript{\rm 1},
    Yikai Li\textsuperscript{\rm 1},
    Lei Sun\textsuperscript{\rm 1},
    Shuangping Huang\textsuperscript{\rm 1,2}\corresponding
}
\affiliations{
    \textsuperscript{\rm 1}South China University of Technology, \textsuperscript{\rm 2}Pazhou Lab

    eepwj@scut.edu.cn, eehsp@scut.edu.cn
}

\begin{document}

\maketitle

\begin{abstract}
Zero-Shot Video Moment Retrieval (ZSVMR) aims to localize query-relevant moments in raw videos without manual temporal annotations for training. Existing approaches typically exploit vision-language models (VLMs) to generate pseudo temporal boundaries for training or to perform dense frame-level similarity matching at inference. Both paradigms require fine-grained temporal signals from VLMs despite their limited ability to model inter-frame relations, yielding noisy supervision or inefficient matching. In this work, we revisit what VLMs can reliably contribute to ZSVMR and propose the \textbf{S}alient \textbf{P}oint-guided \textbf{A}lignment \textbf{N}etwork (SPAN). Our key insight is that, while VLMs struggle to infer complete moment boundaries from temporal transitions, they are better suited to identifying representative timestamps and capturing their visual semantics. SPAN therefore shifts the supervisory interface from noisy pseudo intervals to more reliable point-caption pairs. Specifically, its Salience-Aware Point Miner identifies salient timestamps and captions them to form point-caption pairs; its Temporal-Semantic Point Refiner refines these pairs through semantics-preserving linguistic alignment and intra-video temporal consolidation; and its Point-Guided Localization Module transfers the refined pairs as temporal and semantic priors to a weakly supervised localizer, which predicts complete intervals. Experiments on Charades-STA and ActivityNet Captions demonstrate the effectiveness of SPAN and validate the benefit of pseudo-point supervision for ZSVMR. Codes are available at \url{https://github.com/ticatt/SPAN}.
\end{abstract}

\section{Introduction}

Video Moment Retrieval (VMR) aims to localize a temporal interval within a video from a textual query, supporting various applications such as surveillance analysis, video search, and human--robot interaction~\cite{lyu2023novel,dong2021dual,huang2018predicting,huang2020mutual}. Conventional supervised VMR methods rely on large-scale datasets with precise query--moment annotations~\cite{mun2020local,liu2022memory}. Unlike web-scale image--text pairs, these annotations are costly to acquire and often ambiguous around gradual event transitions. Zero-shot VMR (ZSVMR) alleviates this dependence by deriving query-relevant temporal evidence directly from raw videos via pretrained vision-language models (VLMs), without query--moment annotations for model training~\cite{gao2021learning,nam2021zero}.

\begin{figure}[t]
\centering
\includegraphics[width=0.84\columnwidth]{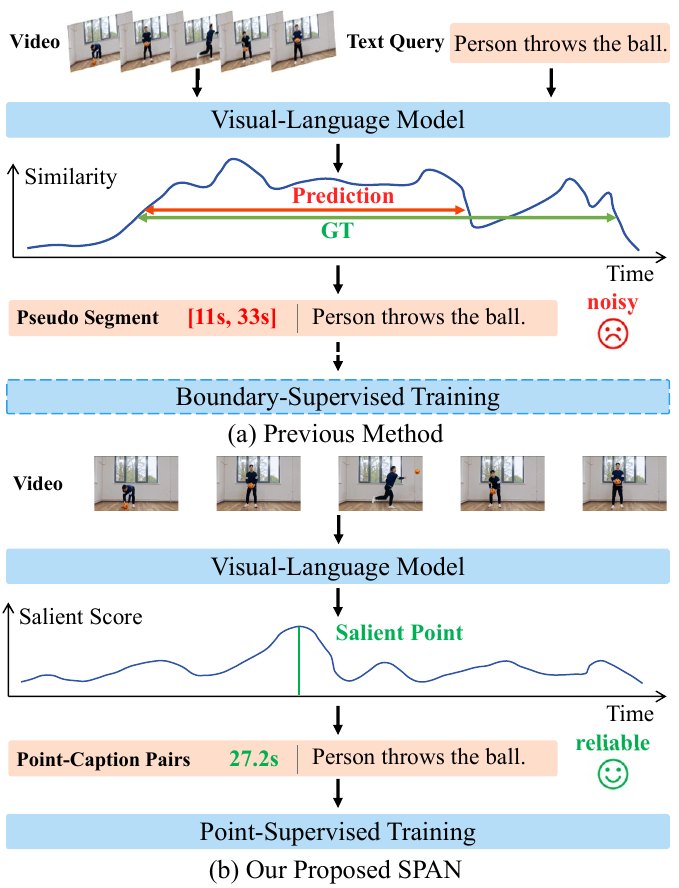}
\caption{Temporal localization paradigms in ZSVMR. (a) Existing methods either construct pseudo intervals for training or localize moments from dense matching curves. The former propagates boundary noise, whereas the latter depends on heuristic thresholds and post-processing. (b) SPAN instead mines salient point-caption pairs of event occurrence, without imposing uncertain boundaries, and transfers them to a localizer that predicts complete intervals.}
\label{fig:concept}
\vspace{-8pt}
\end{figure}

Despite the promise of ZSVMR, extracting reliable temporal localization cues from raw videos remains challenging. Existing methods mainly follow two paradigms. Pseudo-boundary methods generate complete temporal intervals for training a localization model~\cite{wang2022prompt,zheng2023generating,deng2025boundary}. Subtle event transitions across adjacent frames make such intervals noisy, causing their errors to propagate to the localization model. Training-free methods instead localize moments directly from dense video--text matching~\cite{qu2024chatvtg,xu2025zero}. Repeated cross-modal computation is expensive, particularly for long videos, while unstable similarity curves make predictions dependent on hand-crafted thresholds and post-processing. Both paradigms therefore seek to recover complete intervals from video-side evidence. Yet this evidence more reliably identifies event occurrence than delineates its temporal extent, creating the mismatch illustrated in Figure~\ref{fig:concept}(a).

Motivated by this observation, we replace uncertain pseudo intervals with point-caption pairs as the supervisory signal. A salient point-caption pair provides evidence that an event occurs at a representative instant without imposing an uncertain start or end. By coupling event semantics with a specific timestamp, such pairs provide localized evidence for query--moment correspondence, as illustrated in Figure~\ref{fig:concept}(b). We therefore propose the \textbf{S}alient \textbf{P}oint-guided \textbf{A}lignment \textbf{N}etwork (SPAN). Its Salience-Aware Point Miner identifies salient timestamps and generates event descriptions to form point-caption pairs. A Temporal-Semantic Point Refiner then reduces the linguistic gap between generated captions and human queries while consolidating redundant neighboring pairs. Finally, a Point-Guided Localization Module transfers the refined pairs to a localization model through temporal point alignment and point-aware proposal ranking, enabling it to predict complete intervals.

Our contributions are threefold. \textbf{First}, we propose SPAN, a ZSVMR framework that replaces uncertain pseudo intervals with salient point-caption pairs. To realize this formulation, we construct the pairs through salience-aware mining and temporal-semantic refinement. \textbf{Second}, we develop a point-guided localization module that transfers the refined pairs as temporal and semantic priors through temporal point alignment and point-aware proposal ranking. \textbf{Third}, extensive experiments on Charades-STA and ActivityNet Captions demonstrate the effectiveness of SPAN and validate the advantage of point-caption pairs over pseudo boundaries.

\section{Related Work}

\textbf{Zero-shot video moment retrieval.}
Existing ZSVMR approaches mainly differ in whether they construct interval-level pseudo supervision offline or localize each query from dense matching at test time. PSVL~\cite{nam2021zero} constructs video--text pairs through visual clustering and vocabulary matching; PZVMR~\cite{wang2022prompt}, LFVL~\cite{kim2023language}, LoVe~\cite{lu2024zero}, and SPL~\cite{zheng2023generating} refine pseudo supervision through prompt-based construction, language-free training, pseudo-query verification, and structured labeling, respectively. These methods still use complete pseudo intervals as training targets. More recent approaches either improve boundary synthesis~\cite{deng2025boundary} or remove training and localize each query through dense similarity, or iterative reasoning, key-frame refinement, or granularity-aware alignment~\cite{qu2024chatvtg,xu2025zero,Banditakkarakul_2026_CVPR,jeon2026granalign}. In contrast, SPAN mines and refines semantically salient point-caption pairs offline from raw videos, then lets the localization model infer interval extent from the resulting point-level evidence.

\textbf{Point-supervised temporal grounding.}
Point-supervised methods learn interval localization from a labeled timestamp, whereas SPAN automatically mines point-caption pairs from unlabeled videos. ViGA~\cite{cui2022video} converts a glance annotation into Gaussian masks or attention guidance, and FasterVMR~\cite{jiang2023faster} uses point annotations to regularize negative mining. PS-VTG~\cite{xu2023Point}, D3G~\cite{li2023d3g}, SG-SCI~\cite{wang2024explicit}, and DRONE~\cite{wang2026cross} improve proposal extraction, Gaussian priors, and scale correspondence and cross-modal representation refinement. SPAN instead treats automatically mined points as approximate event centers, preserving localized evidence while avoiding uncertain boundary estimation.

\textbf{Foundation models for video understanding.}
Alongside advances in visual learning~\cite{lin2024handwriting,hu2025replaycad,hu2026immoe} and image retrieval~\cite{peng2025globally,peng2025proxy,peng2026dual}, large language models (LLMs) have strengthened semantic understanding and reasoning~\cite{lin2026atcmd,gong2026learning,guo2026plan}. Vision-language models (VLMs)~\cite{radford2021learning,zhang2025mpdrive} demonstrate strong cross-modal generalization \cite{huang2025open}, inspiring applications in video question answering~\cite{pan2023retrieving}, scene understanding~\cite{li2026segpvsg}, and temporal grounding~\cite{qu2024chatvtg,xu2025zero}. Recent video LLMs, such as VideoChat~\cite{li2025videochat}, and Video-ChatGPT~\cite{maaz2024video}, VideoITG~\cite{Wang_2026_CVPR}, and TimeLens2~\cite{zhu2026timelens2} further enhance temporal reasoning by integrating visual encoders with LLMs. Despite these advances, most methods use VLMs as feature encoders, similarity scorers, or pseudo-boundary generators, leaving their potential for localized reliable semantic supervision \cite{xu2026improving} underexplored. SPAN instead exploits this ability to identify salient timestamps and uses their local semantic cues as point-level supervision for ZSVMR.

\section{Method}

\begin{figure*}[t]
\centering
\includegraphics[width=0.96\textwidth]{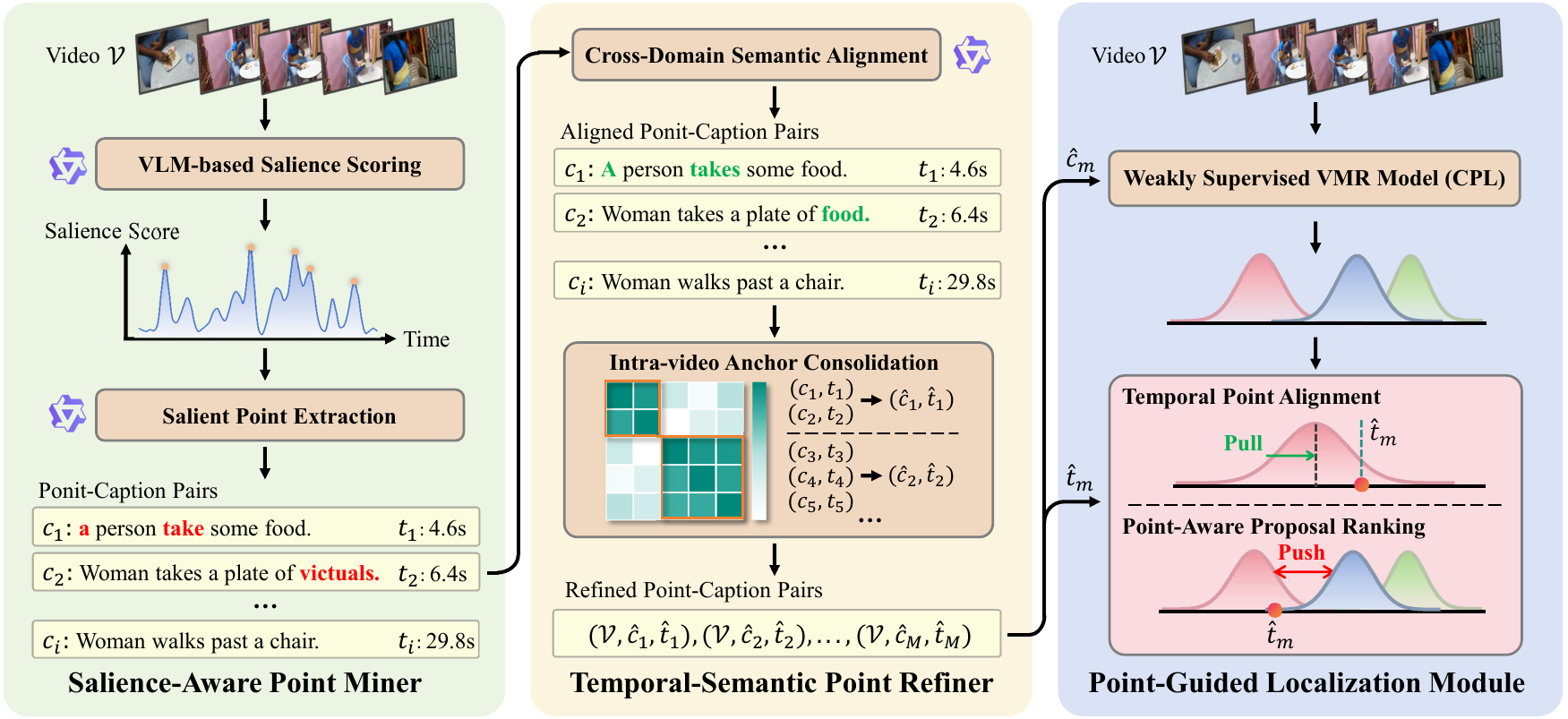}
\caption{Overview of SPAN. The Salience-Aware Point Miner processes raw videos to select salient timestamps and captions them as point-caption pairs. The Temporal-Semantic Point Refiner aligns caption style with retrieval queries and consolidates redundant pairs. The Point-Guided Localization Module uses each refined pair to guide CPL through temporal point alignment and point-aware proposal ranking.}
\label{fig:overview}
\end{figure*}

As illustrated in Figure~\ref{fig:overview}, SPAN replaces uncertain pseudo intervals with semantically informative point-caption pairs for ZSVMR. It first mines salient timestamps and their descriptions from raw videos, then refines the resulting pairs to be temporally sparse and semantically aligned, and finally uses them to train a localizer for complete-interval prediction. SPAN consists of three components: a Salience-Aware Point Miner, a Temporal-Semantic Point Refiner, and a Point-Guided Localization Module. The first two components are applied once to construct training pairs from unlabeled videos, while the localization module uses the refined pairs to train the localizer.

\subsection{Salience-Aware Point Miner}

This module constructs point-caption pairs by identifying event-relevant timestamps and describing their visual semantics. By grounding supervision on salient timestamps rather than uncertain boundaries, it provides a more reliable foundation for ZSVMR.

\textbf{VLM-based salience scoring.}
Given a video $\mathcal V$ of duration $D$, we sample candidate timestamps $\{t_i\}_{i=1}^{L}$ at a fixed temporal interval and extract a clip $v_i$ of duration $\delta$ centered at each $t_i$. A frozen VLM receives the clip-prompt pair $(v_i,\mathcal P_{\mathrm{sal}})$, where $\mathcal P_{\mathrm{sal}}$ is a binary salience prompt that asks whether a clear dynamic event occurs. Using its ``Yes'' and ``No'' logits $l_i^{\mathrm{yes}}$ and $l_i^{\mathrm{no}}$, we define the salience score as
\begin{equation}
s_i=\frac{\exp(l_i^{\mathrm{yes}})}{\exp(l_i^{\mathrm{yes}})+\exp(l_i^{\mathrm{no}})},
\end{equation}
yielding a salience curve $\mathcal S=\{s_i\}_{i=1}^{L}$ over the video. The continuous score retains relative confidence across sampled clips for salience point extraction, unlike a decoded ``Yes''/``No'' output that provides only a binary decision.

\textbf{Salience point extraction.}
To identify representative timestamps from $\mathcal S$, we use adaptive peak detection to prioritize high-salience points while suppressing temporal redundancy. We first detect local maxima as candidate peaks. Due to variations in action density and score calibration across videos, a fixed threshold is inadequate; we therefore derive an adaptive threshold from the statistics of $\mathcal S$:
\begin{equation}
\tau=\max\!\left(0.5,\,P_{50}(\mathcal S)+\gamma[P_{90}(\mathcal S)-P_{50}(\mathcal S)]\right),
\end{equation}
where $P_q$ is the $q$th percentile and $\gamma$ controls the required prominence above the median. Candidate peaks must exceed both temporal neighbors and $\tau$. We process them in descending score order and greedily suppress candidates within a minimum temporal separation of a selected peak, producing $\{t_k\}_{k=1}^{K}$. This combination adapts the score threshold per video while preventing action-dense regions from dominating the pseudo-label set.

For each retained timestamp $t_k$, the captioning VLM receives the corresponding clip and an event-focused prompt $\mathcal P_{\mathrm{cap}}$. Unlike the binary salience query, this stage requests a concise and specific description of the event at $t_k$. The resulting caption $c_k$ forms $(\mathcal V,t_k,c_k)$. Collectively, these pairs provide reliable supervisory signals for subsequent localization. Exact prompt templates are provided in the supplement.

\subsection{Temporal-Semantic Point Refiner}

Although mined point-caption pairs provide salient visual evidence, generated captions may differ from human queries, and adjacent points may be redundant. This module addresses linguistic and temporal discrepancies through cross-domain semantic alignment and intra-video point consolidation.

\textbf{Cross-domain semantic alignment.}
VLM captions and human queries can describe the same event with different syntax, vocabulary, and abstraction; grammar and spelling errors further enlarge this text-domain gap. A lightweight LLM therefore applies the same prompt $\mathcal P_{\mathrm{align}}$ to generated captions and test queries, normalizing both into a more consistent linguistic form. It standardizes wording and action-centric syntax while preserving the original subject, action, and meaning without inferring new actions. This is stylistic normalization rather than semantic compression. Applying the operation to both domains avoids the train--test mismatch introduced by one-sided rewriting in moment localization.

\textbf{Intra-video point consolidation.}
Dense event regions may yield several adjacent points with near-duplicate descriptions. After sorting points temporally, we encode each aligned caption as $\mathbf e_k$ with a frozen text model and construct
\begin{equation}
W_{ij}=\frac{\mathbf e_i^{\top}\mathbf e_j}{\|\mathbf e_i\|\,\|\mathbf e_j\|}.
\end{equation}
Only consecutive points are eligible for merging, preserving temporal locality and preventing similar actions at distant times from being collapsed. Maximal runs satisfying $W_{k,k+1}>\tau_{\mathrm{group}}$ form a group $\mathcal G$. We retain the caption of its middle point as the representative caption $\hat c_m$ and move the representative timestamp to
\begin{equation}
\hat t=\frac{1}{|\mathcal G|}\sum_{k\in\mathcal G}t_k.
\end{equation}
Ungrouped points remain unchanged. Averaging timestamps places the anchor near the center of the merged points, while retaining an observed middle caption avoids synthesizing new semantics during merging. The resulting $\{(\mathcal V,\hat t_m,\hat c_m)\}_{m=1}^{M}$ is temporally sparse and semantically non-redundant, providing more reliable supervision for downstream video moment retrieval.

\subsection{Point-Guided Localization}

\begin{figure}[t]
\centering
\includegraphics[width=0.88\columnwidth]{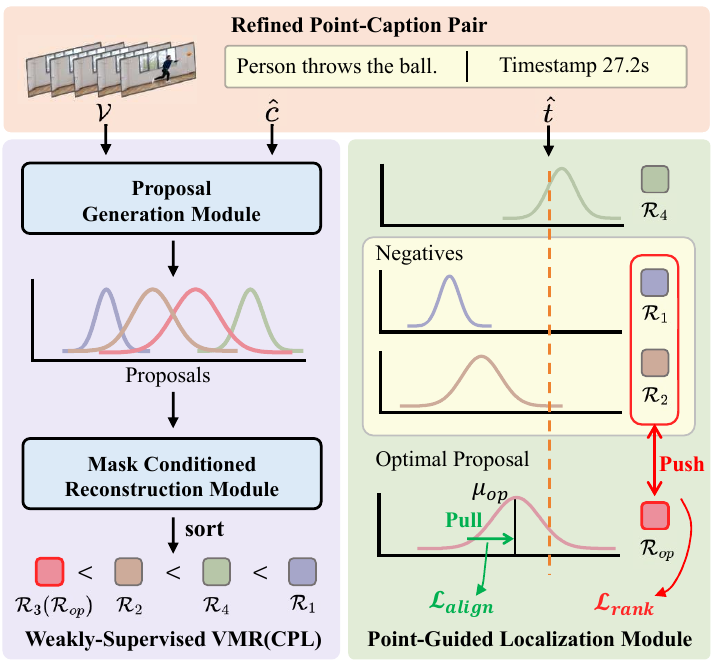}
\caption{Point-guided supervision of CPL. The refined pair aligns the optimal proposal with its timestamp and provides a ranking signal against proposals that miss it.}
\label{fig:localizer}
\end{figure}

To predict complete intervals from refined point-caption pairs, we build on CPL~\cite{zheng2022weaklyb}, a weakly supervised proposal-based VMR framework. SPAN augments CPL's reconstruction-based proposal learning with temporal point alignment and point-aware proposal ranking, injecting each pair's temporal and semantic cues (Figure~\ref{fig:localizer}).

For a refined pair $(\mathcal V,\hat t,\hat c)$, CPL encodes video and text features and predicts $N$ Gaussian proposals $\{P_i=(\mu_i,\sigma_i)\}_{i=1}^{N}$, where $\mu_i$ and $\sigma_i$ are its sigmoid-normalized center and full width in $(0,1)$. Each proposal spans $[\max(0,\mu_i-\sigma_i/2),\min(1,\mu_i+\sigma_i/2)]$ in normalized video time; $\hat t$ is likewise normalized. To assess each proposal's semantic correspondence, each proposal feature reconstructs the text representation, yielding an error $\mathcal R_i$; lower error indicates stronger correspondence. Let $i_{\mathrm{op}}=\arg\min_i\mathcal R_i$; $P_{\mathrm{op}}=P_{i_{\mathrm{op}}}$ and $\mathcal R_{\mathrm{op}}=\mathcal R_{i_{\mathrm{op}}}$ denote the selected proposal and its error. CPL is trained with its original contrastive proposal objective $\mathcal L_{\mathrm{cpl}}$. Although CPL provides coarse video--text alignment, it lacks explicit temporal supervision for accurate proposal positioning and for distinguishing semantically similar proposals. To this end, we further impose two point-guided losses.

\textbf{Temporal point alignment.}
Each refined pair provides a timestamp as coarse temporal evidence, while CPL infers the complete interval. Since $\hat t$ is a representative timestamp rather than an exact event center, we impose the following soft temporal constraint:
\begin{equation}
\mathcal L_{\mathrm{align}}=\frac{(\mu_{\mathrm{op}}-\hat t)^2}{2(\sigma_{\mathrm{op}}^2+\epsilon)}+\lambda\log(\sigma_{\mathrm{op}}+\epsilon).
\end{equation}
The center penalty is relaxed for wider proposals, while $\lambda\log(\sigma_{\mathrm{op}}+\epsilon)$ penalizes excessive width. Here $\epsilon=10^{-4}$ ensures a finite lower bound without imposing a minimum width. Thus, the loss provides soft center guidance without prescribing event extent.

\textbf{Point-aware proposal ranking.}
Temporal point alignment alone does not distinguish proposals by whether they cover the timestamp. A proposal covers $\hat t$ if its clipped interval contains the timestamp. Let $\mathcal N$ denote the other proposals that do not cover $\hat t$, with mean reconstruction error $\bar{\mathcal R}_{\mathrm{neg}}$. We require the selected proposal to have a lower error than these alternatives by a margin of $m$:
\begin{equation}
\mathcal L_{\mathrm{rank}}=\max(\mathcal R_{\mathrm{op}}-\bar{\mathcal R}_{\mathrm{neg}}+m,0).
\end{equation}
We set $\mathcal L_{\mathrm{rank}}=0$ when $\mathcal N$ is empty and use a fixed fallback penalty of 1.0 when $P_{\mathrm{op}}$ does not cover $\hat t$. This loss encourages proposal ranking by semantic relevance under point guidance rather than reconstruction error alone.

The total training loss is
\begin{equation}
\mathcal L_{\mathrm{total}}=\mathcal L_{\mathrm{cpl}}+\alpha_1\mathcal L_{\mathrm{align}}+\alpha_2\mathcal L_{\mathrm{rank}}.
\end{equation}
Here, $\alpha_1$ and $\alpha_2$ weight the point-guided terms. At inference, the alignment prompt normalizes the query, and CPL returns the proposal with minimum reconstruction error as the final prediction. 

\section{Experiments}

\begin{table*}[t]
\centering
\small
\begin{tabular}{@{\hspace{3.2pt}}l@{\hspace{6.4pt}}c@{\hspace{6.4pt}}c@{\hspace{6.4pt}}c@{\hspace{6.4pt}}c@{\hspace{6.4pt}}c@{\hspace{6.4pt}}c@{\hspace{6.4pt}}c@{\hspace{6.4pt}}c@{\hspace{6.4pt}}c@{\hspace{3.2pt}}}
\toprule
\multirow{2}{*}{Method} & \multirow{2}{*}{Sup.} & \multicolumn{4}{c}{Charades-STA} & \multicolumn{4}{c}{ActivityNet Captions} \\
& & R@0.3 & R@0.5 & R@0.7 & mIoU & R@0.1 & R@0.3 & R@0.5 & mIoU \\
\midrule
LCNet~\cite{yang2021local} & Weak & 59.60 & 39.19 & 18.87 & 38.94 & 78.58 & 48.49 & 26.33 & 34.29 \\
CNM~\cite{zheng2022weaklya} & Weak & 60.39 & 35.43 & 15.45 & -- & 78.13 & 55.68 & 33.33 & -- \\
CPL~\cite{zheng2022weaklyb} & Weak & 66.40 & 49.24 & 22.39 & -- & 82.55 & 55.73 & 31.37 & -- \\
\midrule
ViGA~\cite{cui2022video} & Point & 71.21 & 45.02 & 20.27 & 44.57 & -- & 59.61 & 35.79 & 40.12 \\
PS-VTG~\cite{xu2023Point} & Point & 60.04 & 39.22 & 20.17 & 39.77 & -- & 59.71 & 39.59 & 41.49 \\
SG-SCI~\cite{wang2024explicit} & Point & 70.30 & 52.07 & 27.23 & 46.77 & -- & -- & -- & -- \\
\midrule
UVMR~\cite{gao2021learning} & Zero & 46.69 & 20.14 & 8.27 & -- & \underline{69.63} & 46.15 & 26.38 & -- \\
PSVL~\cite{nam2021zero} & Zero & 46.17 & 31.29 & 14.17 & 31.24 & -- & 44.74 & 30.08 & 29.62 \\
PZVMR~\cite{wang2022prompt} & Zero & 46.83 & 33.21 & 18.51 & 32.62 & -- & 45.73 & 31.26 & 30.35 \\
LFVL~\cite{kim2023language} & Zero & 52.95 & 37.24 & 19.33 & 36.05 & 61.35 & 47.61 & \underline{32.59} & 31.85 \\
SPL~\cite{zheng2023generating} & Zero & \underline{60.73} & 40.70 & 19.62 & \underline{40.47} & -- & \underline{50.24} & 27.24 & \textbf{35.44} \\
LoVe~\cite{lu2024zero} & Zero & 47.74 & 34.62 & 20.16 & 32.97 & -- & 50.20 & 31.45 & 33.25 \\
ART~\cite{jiang2024zero} & Zero & 57.31 & 41.13 & \underline{22.12} & 39.01 & 67.21 & 49.42 & \textbf{32.68} & 33.42 \\
ZSVMR~\cite{luo2024zero} & Zero & 56.77 & \underline{42.93} & 20.13 & 37.92 & -- & 48.28 & 27.90 & 32.37 \\
CORONET~\cite{holla2024commonsense} & Zero & 50.98 & 33.18 & 16.48 & 33.06 & -- & 45.43 & 28.27 & 30.88 \\
ChatVTG~\cite{qu2024chatvtg} & Zero & 52.69 & 33.01 & 15.89 & 34.87 & -- & 40.67 & 22.49 & 27.21 \\
Moment-GPT~\cite{xu2025zero} & Zero & 58.20 & 38.40 & 21.60 & 36.50 & -- & 48.10 & 31.10 & 30.80 \\
\textbf{SPAN} & Zero & \textbf{64.28} & \textbf{47.25} & \textbf{23.05} & \textbf{42.22} & \textbf{76.40} & \textbf{51.66} & 28.34 & \underline{33.48} \\
\bottomrule
\end{tabular}
\caption{Comparison on Charades-STA and ActivityNet Captions. Sup. denotes weakly supervised, point-supervised, and zero-shot methods; bold/underlined values mark the best/second-best zero-shot results.}
\label{tab:sota}
\end{table*}

\subsection{Experiment Setup}

\textbf{Datasets.}
Charades-STA~\cite{gao2017tall} contains 12,408/3,720 train/test query--moment pairs from 5,338/1,334 videos. Its queries, target moments, and videos average 7.2 words, 8.1s, and 30.6s, respectively. ActivityNet Captions~\cite{caba2015activitynet,krishna2017dense} contains 19,290 videos and 37,417/17,505/17,031 moments in train/val1/val2. Its queries, target moments, and videos average about 14 words, 36.2s, and 117.6s, respectively. We use the official Charades-STA test split and ActivityNet val1/val2 for validation/test, providing complementary short- and long-video evaluations.

\textbf{Evaluation Metrics.}
R@$\theta$ is the percentage of predictions whose temporal Intersection-over-Union (IoU) with ground truth is at least $\theta$; mIoU averages IoU over all predictions. We report $\theta\in\{0.3,0.5,0.7\}$ on Charades-STA and $\theta\in\{0.1,0.3,0.5\}$ on ActivityNet Captions.

\textbf{Implementation Details.}
Qwen3-VL-8B~\cite{Qwen3-VL} performs VLM-based salience scoring, Qwen3.5-plus generates event captions via API, Qwen3-8B~\cite{qwen3} performs cross-domain semantic alignment, and Qwen3-Embedding-8B~\cite{qwen3embedding} performs intra-video point consolidation. All foundation models are frozen; only the CPL localizer is trained. We sample timestamps every 2s and use clips with $\delta=2$s. Pseudo-pair construction and model training use unlabeled training videos, yielding 19,321 Charades-STA and 33,888 ActivityNet Captions refined pairs. Hyperparameters were selected by R@0.5/mIoU on a held-out 10\% labeled subset of the Charades-STA training split without test-set access. The final localizer was retrained on the full training split using mined pairs only; the selected settings were assessed on ActivityNet val1. We retain CPL's base settings and use $\gamma=0.15$, $\tau_{\mathrm{group}}=0.9$, $\lambda=0.2$, $m=0.15$, and $\alpha_1=\alpha_2=0.2$. All local stages run on one RTX 4090 (24GB). Detailed prompts are in the supplement.

\subsection{Comparison with Prior Works}

Table~\ref{tab:sota} shows that, on Charades-STA, SPAN improves over the representative pseudo-boundary zero-shot method SPL by 3.55 R@0.3, 6.55 R@0.5, 3.43 R@0.7, and 1.75 mIoU points. It also exceeds the weakly supervised CPL and the point-supervised ViGA and PS-VTG at R@0.7, although the latter two use human point annotations. On ActivityNet, SPAN is strongest at the coarse R@0.1 and R@0.3 thresholds (76.40 and 51.66). Together, these results demonstrate that point-caption supervision provides effective temporal and semantic cues for zero-shot localization across different video time scales.

\subsection{Analysis of Point Supervision}

\textbf{Pseudo-point quality.}
We assess mined-point quality using Charades-STA annotations solely for post-hoc evaluation. Each GT query is matched to its closest in-video caption using Qwen3-Embedding-8B, retaining matches above 0.8. In-GT and normalized distance are evaluated on 550 GT queries shared by all methods. Hit@4 measures the fraction of all GT intervals containing at least one of four selected points per video, without semantic filtering. Normalized distance is defined as
\begin{equation}
d_{\mathrm{norm}}=\frac{|t-(s+e)/2|}{e-s}.
\end{equation}

\begin{table}[!t]
\centering
\small
\setlength{\tabcolsep}{4pt}
\begin{tabular}{lccc}
\toprule
Point source & In-GT $\uparrow$ & Norm. dist. $\downarrow$ & Hit@4 $\uparrow$ \\
\midrule
Boundary center & 47.1 & 0.916 & 61.6 \\
Random & 56.4 & 0.902 & 66.4 \\
Uniform & 54.4 & 0.912 & 84.9 \\
K-means & 52.2 & 0.959 & 67.1 \\
SPAN & \textbf{59.6} & \textbf{0.887} & \textbf{88.2} \\
\bottomrule
\end{tabular}
\caption{Point quality on Charades-STA. In-GT and normalized distance use 550 common GT matches; Hit@4 assesses GT-guided coverage over all GT intervals with four points per video.}
\label{tab:point-quality-main}
\end{table}
Under the shared evaluation subset, SPAN exceeds pseudo-boundary centers by 12.5 points in In-GT and achieves the best GT-guided Hit@4 coverage without semantic filtering. To evaluate the effect of salience-aware mining, we compare it with Random, Uniform, and K-means point-mining strategies under the same four-point budget. Random selects timestamps directly, Uniform distributes them across the video, and the feature-based K-means baseline clusters C3D features~\cite{tran2015learning} and selects each cluster's temporal center. Table~\ref{tab:point-quality-main} shows that SPAN leads all baselines across the three metrics. 

\begin{figure*}[t]
\centering
\begin{tabular}{ccc}
\includegraphics[width=0.29\textwidth]{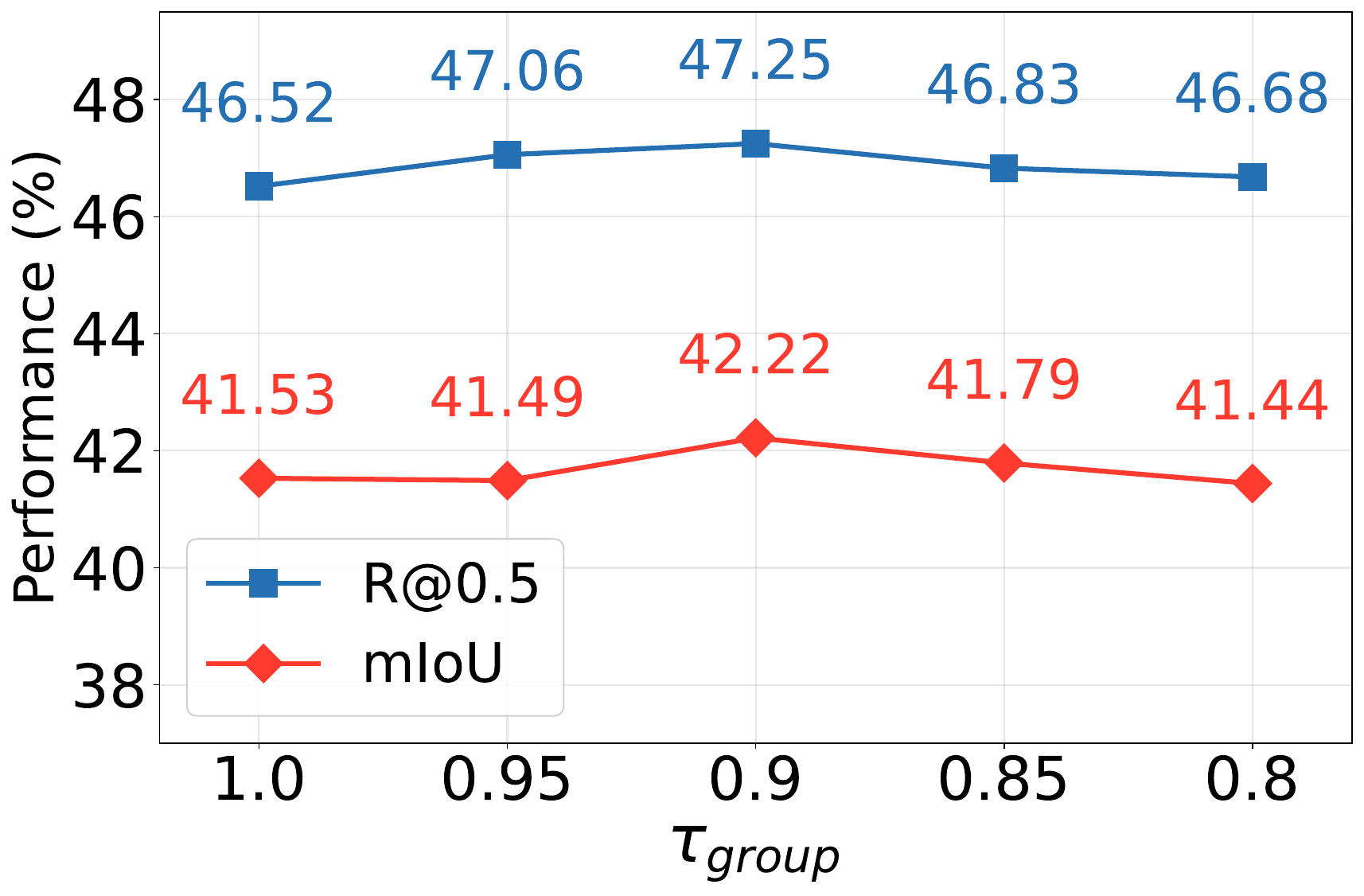} &
\includegraphics[width=0.29\textwidth]{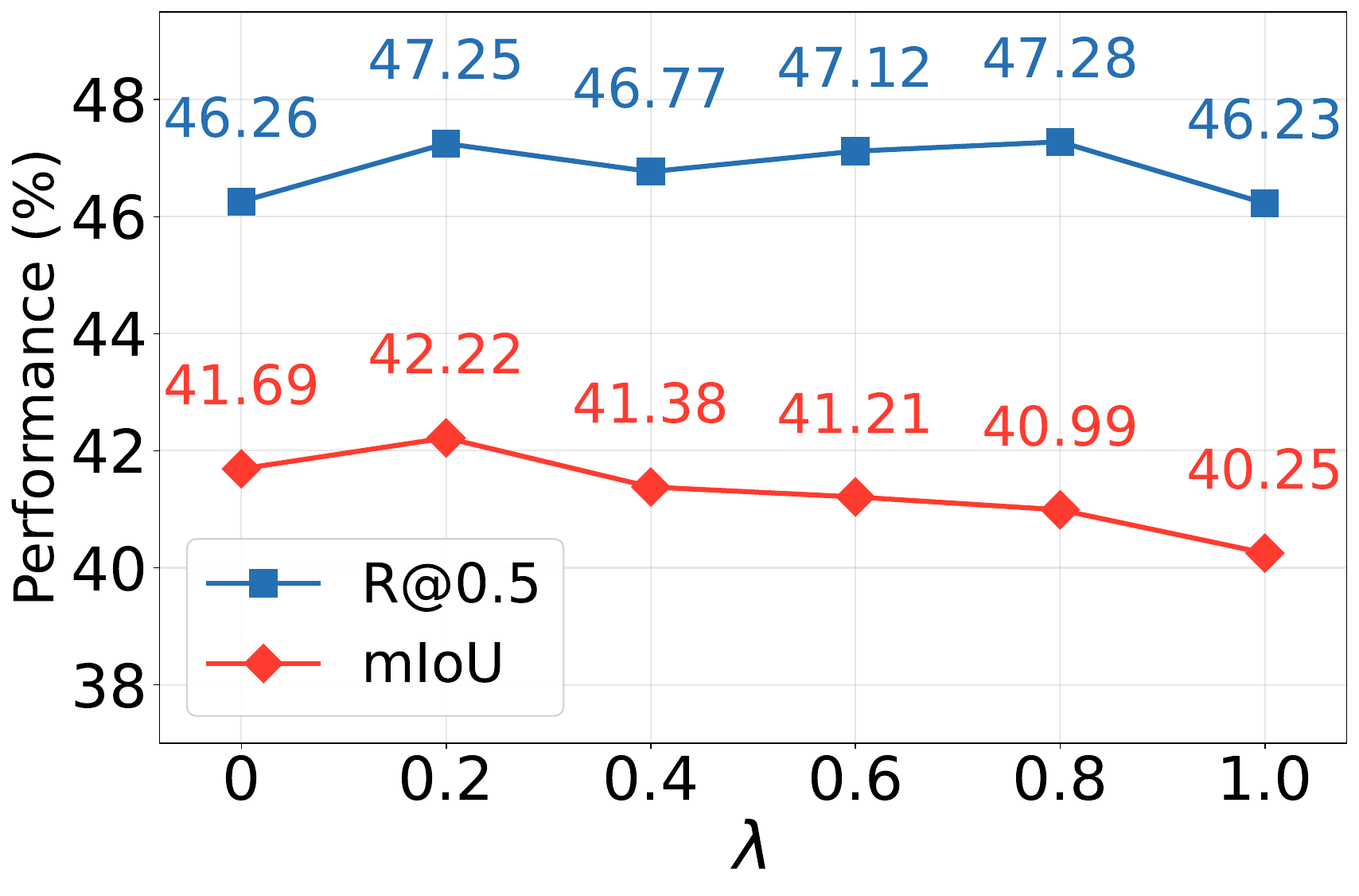} &
\includegraphics[width=0.29\textwidth]{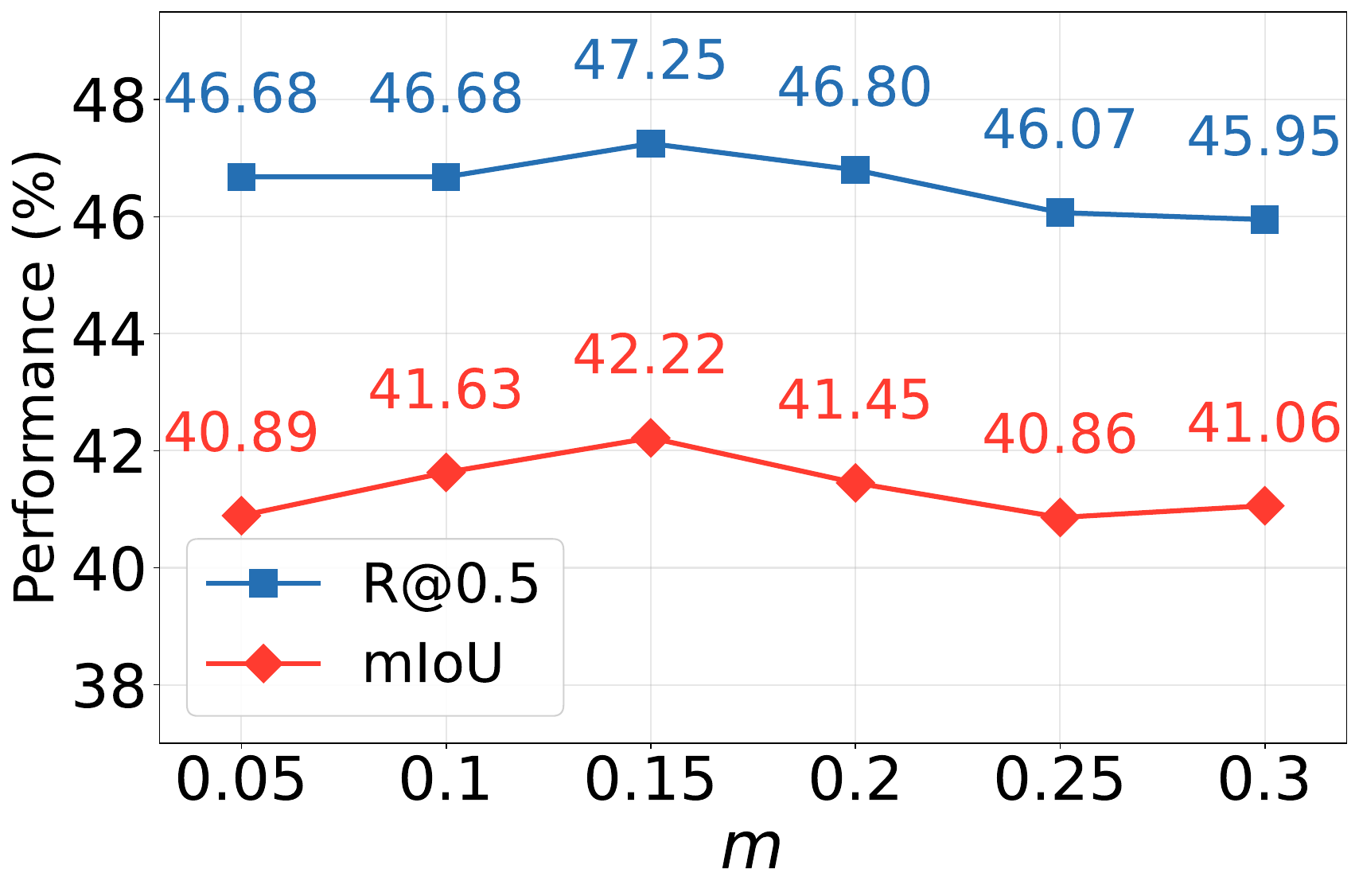} \\
(a) $\tau_{\mathrm{group}}$ & (b) $\lambda$ & (c) $m$
\end{tabular}
\caption{Effects of key hyperparameters on Charades-STA: (a) point-consolidation similarity threshold, (b) width-regularization coefficient, and (c) point-aware ranking margin.}
\label{fig:hyperparams}
\vspace{-5pt}
\end{figure*}

\textbf{Pseudo-point vs. pseudo-boundary supervision.}
To assess the impact of the supervision form, we retain CPL's architecture and reconstruction objective, train it on the same refined point-caption pairs generated by SPAN, and denote this localizer as CPL$^{*}$; only the temporal guidance is changed. In CPL$^{*}$ + point, $\mathcal L_{\mathrm{align}}$ aligns the selected proposal center with its mined timestamp, while $\mathcal L_{\mathrm{rank}}$ uses point coverage to identify negative proposals. In CPL$^{*}$ + boundary, we replace $\mathcal L_{\mathrm{align}}$ with $1-\mathrm{IoU}$ between the selected proposal and the corresponding SPL-style pseudo boundary. For ranking, proposal--boundary IoU of at least 0.5 defines positive proposals and lower overlap defines negatives; the remaining ranking objective is unchanged.

\begin{table}[!t]
\centering
\small
\begin{tabular}{lcccc}
\toprule
Method & R@0.3 & R@0.5 & R@0.7 & mIoU \\
\midrule
CPL$^{*}$ & 61.30 & 45.82 & 20.93 & 40.16 \\
CPL$^{*}$ + boundary & 61.69 & 46.06 & 20.99 & 40.87 \\
CPL$^{*}$ + point & \textbf{64.28} & \textbf{47.25} & \textbf{23.05} & \textbf{42.22} \\
\bottomrule
\end{tabular}
\caption{Pseudo-point vs. pseudo-boundary supervision on Charades-STA. All variants use the same refined point-caption pairs generated by SPAN.}
\label{tab:interface-main}
\vspace{-6pt}
\end{table}

Table~\ref{tab:interface-main} shows that boundary guidance improves CPL$^{*}$ only modestly, whereas point guidance adds 2.59 R@0.3, 2.06 R@0.7, and 1.35 mIoU over the boundary variant. The complete pseudo intervals reach only 23.84\%/9.36\% at IoU 0.5/0.7 against their matched ground-truth intervals (supplement), explaining why their extra extent may be less useful than a more reliable point.

Taken together, these comparisons reveal a reliability--completeness trade-off. A pseudo boundary supplies both center and extent, but incorrect endpoints inject two structured errors into alignment and negative selection. A point avoids imposing this uncertain extent while retaining localized temporal evidence for complete-interval prediction. At the measured pseudo-label quality, this cleaner but weaker constraint is more useful than the extra boundary.

\subsection{Ablation Studies}

\begin{table}[!t]
\centering
\small
\resizebox{\linewidth}{!}{%
\begin{tabular}{@{}l@{\hspace{3pt}}l@{\hspace{3pt}}c@{\hspace{3pt}}c@{\hspace{3pt}}c@{\hspace{3pt}}c@{}}
\toprule
Component & Setting & R@0.3 & R@0.5 & R@0.7 & mIoU \\
\midrule
\multirow{4}{*}{Miner} & Random sampling & 61.56 & 44.36 & 20.74 & 40.13 \\
& Uniform sampling & 62.76 & 45.14 & 21.18 & 40.66 \\
& K-means clustering & 63.43 & 46.61 & 20.71 & 41.27 \\
& Salience-aware mining & \textbf{64.28} & \textbf{47.25} & \textbf{23.05} & \textbf{42.22} \\
\midrule
\multirow{3}{*}{Refiner} & No refinement & 60.32 & 43.70 & 20.55 & 39.62 \\
& Semantic alignment & 63.14 & 46.52 & 22.32 & 41.53 \\
& Alignment + consolidation & \textbf{64.28} & \textbf{47.25} & \textbf{23.05} & \textbf{42.22} \\
\midrule
\multirow{4}{*}{Losses} & No point loss & 61.30 & 45.82 & 20.93 & 40.16 \\
& $\mathcal L_{\mathrm{align}}$ only & 63.77 & 46.49 & 22.29 & 41.63 \\
& $\mathcal L_{\mathrm{rank}}$ only & 62.76 & 46.90 & 22.55 & 41.59 \\
& Both losses & \textbf{64.28} & \textbf{47.25} & \textbf{23.05} & \textbf{42.22} \\
\bottomrule
\end{tabular}
}
\caption{Ablation studies on Charades-STA for the Salience-Aware Point Miner, Temporal-Semantic Point Refiner, and point-guided losses.}
\label{tab:ablation}
\vspace{-9pt}
\end{table}

\textbf{Salience-aware point mining.} To evaluate the effectiveness of the Salience-Aware Point Miner, we replace it with Random sampling, Uniform sampling, and C3D-based K-means clustering. Table~\ref{tab:ablation} shows that the proposed miner yields the clearest gain at R@0.7, improving by 2.34 points over K-means. This shows that the Salience-Aware Point Miner effectively identifies event-relevant timestamps and provides more accurate temporal cues for localization.

\textbf{Temporal-semantic refinement.} To evaluate the effectiveness of the Temporal-Semantic Point Refiner, we successively enable semantic alignment and intra-video consolidation. Table~\ref{tab:ablation} shows that semantic alignment improves mIoU by 1.91 points, and consolidation further improves mIoU to 42.22. The gains validate the roles of reducing caption--query discrepancy and removing redundant points.

\textbf{Point-guided localization.} To evaluate the effect of the Point-Guided Localization Module, we compare the CPL base with each point-guided loss and their combination. Table~\ref{tab:ablation} shows that $\mathcal L_{\mathrm{align}}$ improves R@0.3 by 2.47 points, as soft center alignment provides coarse temporal guidance for locating the event. In contrast, $\mathcal L_{\mathrm{rank}}$ selects proposals through point-supported reconstruction ranking and yields the larger individual R@0.7 gain of 1.62 points, providing finer-grained guidance for precise localization. Their combination improves mIoU by 2.06 points over CPL, confirming complementary temporal and ranking constraints.

\textbf{Effect of key hyperparameters.} To examine the effects of key hyperparameters, we vary the consolidation threshold $\tau_{\mathrm{group}}$, width-regularization coefficient $\lambda$, and ranking margin $m$ on Charades-STA. Figure~\ref{fig:hyperparams} presents a post-hoc test-set sensitivity analysis of the selected settings $0.9$, $0.2$, and $0.15$. The observed trends are: aggressive consolidation can merge different events, excessive width regularization favors narrow proposals, a small margin insufficiently separates point-supported proposals from alternatives, and a large margin over-constrains ranking.

\subsection{Robustness Analysis}

\textbf{Captioner capacity.} To evaluate the effect of captioner capacity, we replace Qwen3.5-plus with the lighter Qwen3-VL-8B for caption generation. The top half of Table~\ref{tab:robustness} shows that the lighter captioner still reaches 40.93 mIoU, exceeding CPL's 40.16 mIoU in Table~\ref{tab:interface-main}, while Qwen3.5-plus provides a further 1.29 mIoU gain. Thus, SPAN is robust to captioner capacity: a lighter captioner remains effective, while a stronger one produces higher-quality point-caption supervision that SPAN effectively leverages to improve localization.

\textbf{Annotation bias.} To evaluate robustness to annotation bias, we use Charades-CD~\cite{yuan2021closer}, which changes the ground-truth moment distribution between training and OOD testing to test reliance on shared temporal-location and duration priors. The bottom half of Table~\ref{tab:robustness} shows that SPAN improves SPL by 2.48/1.12 mIoU on IID/OOD and exceeds CPL. These results demonstrate SPAN's superior localization accuracy under distribution shift.

\begin{table}[!t]
\centering
\small
\begin{tabular}{lcccc}
\toprule
Caption VLM & R@0.3 & R@0.5 & R@0.7 & mIoU \\
\midrule
Qwen3-VL-8B & 62.35 & 45.44 & 21.09 & 40.93 \\
Qwen3.5-plus & \textbf{64.28} & \textbf{47.25} & \textbf{23.05} & \textbf{42.22} \\
\bottomrule
\end{tabular}

\smallskip

\begin{tabular}{lcc}
\toprule
Method & IID mIoU & OOD mIoU \\
\midrule
CPL (weak) & 35.29 & 33.28 \\
SPL (zero) & 41.32 & 39.61 \\
SPAN (zero) & \textbf{43.80} & \textbf{40.73} \\
\bottomrule
\end{tabular}
\caption{Robustness analysis of caption models on Charades-STA (top) and annotation bias on Charades-CD (bottom).}
\label{tab:robustness}
\vspace{-7pt}
\end{table}

\subsection{Qualitative Analysis}
\begin{figure}[!t]
\centering
\includegraphics[width=\columnwidth]{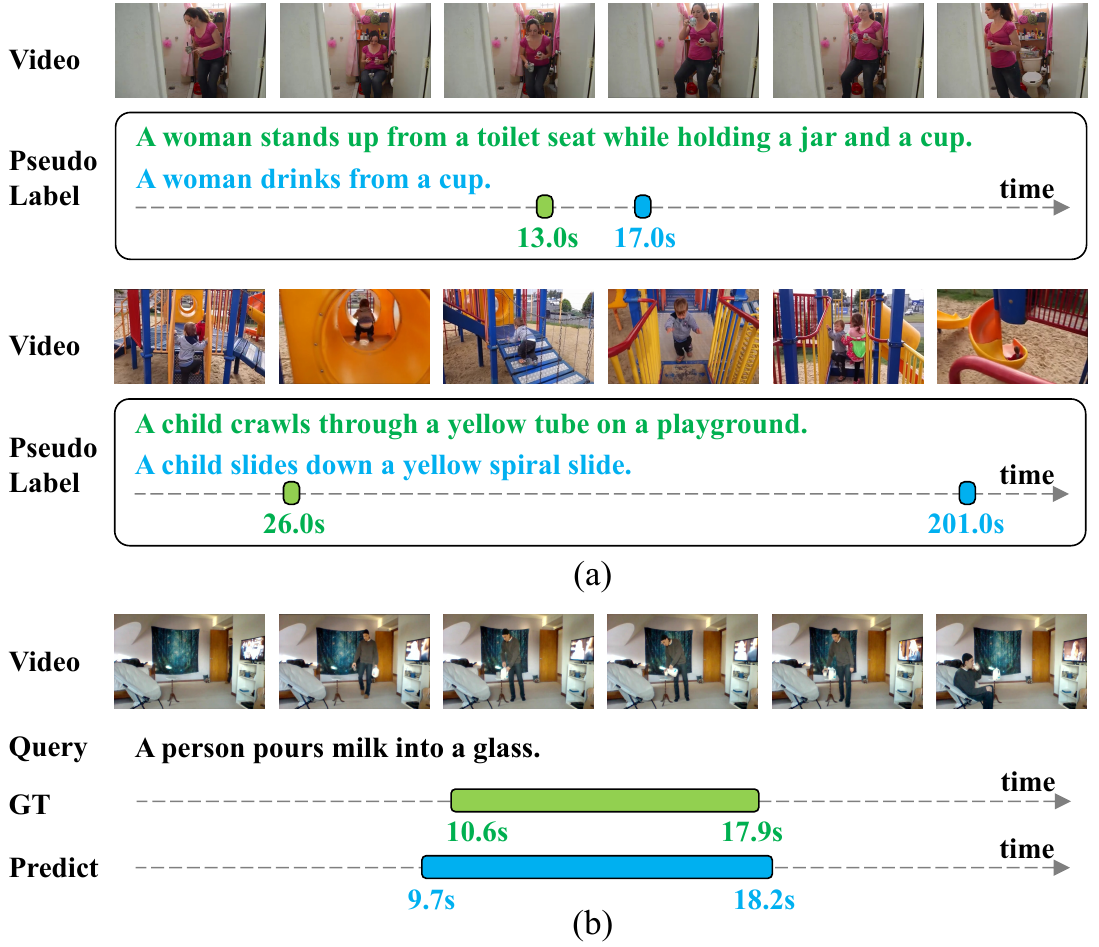}
\caption{Qualitative results. (a) Mined point-caption labels on Charades-STA (top) and ActivityNet Captions (bottom). (b) Predicted and ground-truth intervals on Charades-STA.}
\label{fig:qualitative}
\end{figure}

To provide an intuitive view of the proposed point-level supervision, Figure~\ref{fig:qualitative} visualizes both the mined point-caption supervision and the resulting localization: semantically reliable event timestamps can avoid uncertain pseudo boundaries while still supporting complete-interval prediction. In Figure~\ref{fig:qualitative}(a), the mined points correspond to salient actions, including ``stands up'' at 13.0s and ``drinks'' at 17.0s on Charades-STA. On the longer ActivityNet video, sparse pairs distinguish ``crawls through a yellow tube'' at 26.0s from ``slides down a yellow spiral slide'' at 201.0s, rather than assigning uncertain event extents. In Figure~\ref{fig:qualitative}(b), the point-guided localizer predicts 9.7--18.2s for ``a person pours milk into a glass,'' closely matching the 10.6--17.9s ground-truth interval. Together, these examples show that mined point-caption pairs provide representative timestamps and effective temporal evidence for interval localization.

\subsection{Efficiency and Cost Analysis}
To analyze the efficiency and cost of SPAN, Table~\ref{tab:cost} separates one-time offline point-caption construction from online query inference on Charades-STA. Offline stages process training-split videos, and query time is averaged over the test split. For each training-split video, Salience-Aware Point Mining, Caption generation, Cross-Domain Semantic Alignment, and Intra-video Point Consolidation take 18.48, 17.51, 2.65, and 0.06s on average; Salience-Aware Mining has the 19.3GB peak local memory. Caption generation is the only API operation and costs USD~4.22 for the reported construction run. These one-time costs are incurred before training. At deployment, the video-side construction stages are not rerun; each query undergoes semantic alignment and localization, taking 0.33s/query and 18.6GB on an RTX 4090 with cached video features.

\begin{table}[!t]
    \centering
    \small
    \setlength{\tabcolsep}{5.5pt}
    \begin{tabular}{lccc}
    \toprule
    Operation & Schedule & Average time & Resource \\
    \midrule
Salience-aware mining & Offline & 18.48s/video & 19.3GB \\
Caption generation & Offline & 17.51s/video & API \\
Semantic alignment & Offline & 2.65s/video & 15.8GB \\
Point consolidation & Offline & 0.06s/video & 14.8GB \\
    \midrule
Query inference & Online & 0.33s/query & 18.6GB \\
    \bottomrule
    \end{tabular}
\caption{Efficiency and cost of SPAN on Charades-STA. Offline operations construct point-caption supervision once per training video; online inference is measured per test query.}
    \label{tab:cost}
    \vspace{-5pt}
\end{table}

\section{Conclusion}
In this paper, we revisit the role of vision-language models in zero-shot video moment retrieval and identify a mismatch between the fine-grained temporal supervision required for localization and the local visual semantics that VLMs reliably provide. To address this issue, we propose SPAN, a framework that mines and refines point-caption pairs from raw videos and transfers them to a localization model as temporal and semantic guidance. Extensive experiments show that SPAN achieves strong performance across benchmarks while demonstrating robustness and practical efficiency.

\section{Acknowledgements}
This work was supported by the National Natural Science Foundation of China (NSFC) under Grants 62632003, U26B20302, and 62576139.

\FloatBarrier

\bibliography{span}

\end{document}